\documentclass[letterpaper]{article} 
\usepackage{aaai2027}  
\usepackage[hyphens]{url}  
\usepackage{graphicx} 
\usepackage{natbib}  
\usepackage{caption} 
\usepackage{algorithm}
\usepackage[noend]{algorithmic}
\usepackage{amsmath}
\usepackage{pifont}
\usepackage{xcolor}
\usepackage{makecell}
\usepackage{enumitem}
\usepackage{multirow}
\usepackage{array}
\usepackage{booktabs}

\newcommand{\cmark}{\ding{51}}
\newcommand{\xmark}{\ding{55}}

\title{SuiChat-CN: A Chinese Dataset for Suicide Risk Assessment in Public Telegram Group Chats}
\author{
    Qing Xia\textsuperscript{\rm 1,2},
    Jiaqi Zhu\textsuperscript{\rm 1,2}\corresponding,
    Mingxuan Li\textsuperscript{\rm 3},
    Yanrong Chen\textsuperscript{\rm 4}
}
\affiliations{
    \textsuperscript{\rm 1}Institute of Software, Chinese Academy of Sciences, Beijing, China\\
    \textsuperscript{\rm 2}University of Chinese Academy of Sciences, Beijing, China\\
    \textsuperscript{\rm 3}School of Criminal Investigation, People's Public Security University of China, Beijing, China\\
    \textsuperscript{\rm 4}Department of Endocrinology, the Third Affiliated Hospital of Chongqing Medical University, Chongqing, China\\
    xiaqing2018@iscas.ac.cn,
    zhujq@ios.ac.cn,\\
    20236990@ppsuc.edu.cn,
    chenyanrong@hospital.cqmu.edu.cn
}

\begin{document}

\maketitle

\begin{abstract}

Mental health issues, particularly suicide, remain a major global public health challenge, causing about 720,000 deaths annually and making effective risk detection urgently needed. While prior work has focused on social media posts, suicide-related discussions are increasingly moving to Telegram group chats, where fragmented and multi-party conversations render monitoring difficult. Chinese, one of the world's most widely used languages, also lacks a dedicated group-chat resource for this task. To fill this gap, we develop SuiChat-CN, a Chinese dataset for suicide risk assessment with 7,032 chat segments across five risk levels. We collect public Chinese suicide-related group chats, extract and validate signal words, construct segments through bidirectional context expansion, and annotate each segment through a human-LLM collaborative process. Based on SuiChat-CN, we analyze the characteristics of signal words and evaluate both PLMs and LLMs. Experimental results show that fine-tuned LLMs achieve the best overall performance, while PLMs remain useful under resource-constrained conditions, suggesting that different model families have complementary values. Ablation studies confirm that both signal words and conversational context, as highlighted by SuiChat-CN, are important for risk detection. SuiChat-CN provides a benchmark for supporting early warning in group-chat settings. 

\end{abstract}

\section{Introduction}
\label{sec:introduction}

Mental health issues are widely recognized as critical global public health challenges, with suicide emerging as one of the most pressing concerns \cite{ferrari2024global,bachmann2018epidemiology}. According to the World Health Organization, approximately 720,000 people die by suicide annually, making it the third leading cause of death, especially among young individuals \cite{world2025suicide}. Consequently, early suicide risk detection is urgently needed for enabling timely and targeted intervention. 

The widespread adoption of instant messaging platforms, such as Telegram, allows users to engage in suicide-related discussions within group chats, particularly via public suicide-support groups. In these venues, individuals often disclose suicidal intent, discuss methods, and spread harmful information, making the analysis of these conversations crucial for identifying warning signs and developing prevention strategies. 
However, although numerous studies have focused on creating suicide risk datasets and detection models from social media platforms such as Twitter \cite{sawhney2020time, schoene2022classifying} and Weibo \cite{qi2024sos,qiu2024psyguard,huang2015topic}, these datasets mainly consist of single-author, self-contained posts. By contrast, Telegram group conversations are multi-party and turn-based, and individual messages are often short and dependent on surrounding turns. Consequently, assessing a target user's risk level requires considering both the user's messages and the surrounding discussion \cite{lv-etal-2025-tracking}.

\begin{figure}[tbp]
\centering
\includegraphics[width=\linewidth]{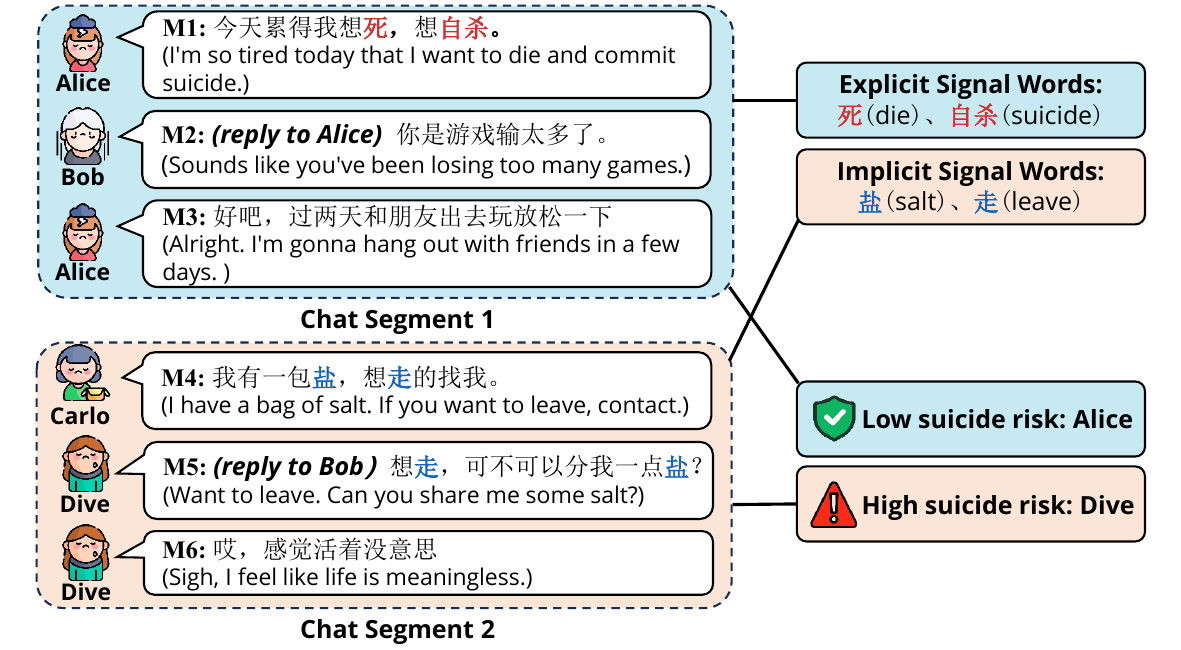} 
\caption{Fragments of two chat segments from a Chinese suicide group with expert-verified risk labels, necessitating contextual information to identify suicidal intent.}
\label{fig:example_in_introduction}
\end{figure}


Figure~\ref{fig:example_in_introduction} illustrates two chat segments from a Chinese suicide group, showing the role of context in identifying the degree of suicidal intent. Alice uses alarming terms such as ``die'' and ``suicide'' in M1, whereas Dive uses implicit words such as ``salt'' and ``leave'' in M5. Isolated-message analysis would be misleading. Experts judged Alice as low risk due to the game-loss context in M2, but Dive as high risk in view of his expression of meaningless life in M6.

This contrast indicates that the characteristics of diverse signal words and strong contextual dependence in group chat are prominent \cite{sawhney2022towards}, and would diminish the effectiveness of existing post-based detection methods. To accommodate this discrepancy, there is a pressing need to develop context-rich datasets tailored to the group chat environment, especially for Chinese, one of the world's most widely used languages. The current scarcity of such resources and benchmarks severely limits the advancement of effective suicide risk detection methods in these emerging scenarios.

To bridge this gap, we construct a Chinese dataset for suicide risk assessment, named SuiChat-CN. The dataset construction follows a human-LLM collaborative pipeline. We first collect messages from public Chinese suicide-related Telegram groups. Three LLMs generate candidate signal words, which are validated by human experts and used to locate suspicious messages and at-risk users. After that, we construct a chat segment for each suspicious message via bidirectional context expansion. The segments are then annotated through LLM pre-labeling and expert review, producing 7,032 annotated chat segments across five risk levels.

Using SuiChat-CN, we analyze signal words and evaluate lexicon-only classifiers, pre-trained language models (PLMs), and LLMs. The results show different strengths across model families. Fine-tuned LLMs perform best overall, API-based LLMs show advantages on the expert-confirmed subset, and PLMs remain useful under limited resources. The ablation study further confirms the importance of both conversational context and signal words.

Our main contributions are as follows:

\begin{itemize}
    \item We construct SuiChat-CN, the first Chinese group-chat dataset for five-level suicide risk assessment. Its construction integrates signal word extraction, bidirectional context expansion, and human-LLM collaborative annotation, yielding 7,032 annotated chat segments with all risk-bearing cases verified by human experts.

    \item We build an expert-validated signal word lexicon for Chinese suicide-related conversations. Our analysis of implicit signal words reveals linguistic characteristics of suicide-related expressions and may inform effective methods and similar lexicons in other languages.

    \item We provide a comprehensive evaluation on SuiChat-CN, showing the complementary value of PLMs and LLMs under different resource conditions. Ablation results further confirm the importance of both signal words and conversational context for a complete dataset.
    
\end{itemize}

\section{Related Work}

\subsection{Suicide Risk Taxonomy}

Existing studies often employ a dichotomous taxonomy, classifying suicide risk into low and high categories \cite{sawhney2018computational, mishra2019snap, qi2023supervised}, but this fails to capture the varying degrees of urgency in suicidal expressions. Recent efforts have proposed more fine-grained taxonomies for Chinese contexts. For example, Qiu et al. \cite{qiu2024psyguard} introduces an 11-level taxonomy based on the Columbia-Suicide Severity Rating Scale (C-SSRS) \cite{posner2011columbia}. However, this level of granularity introduces significant challenges in annotation consistency and may degrade model performance. In fact, experimental evaluation on the fine-grained dataset \cite{qiu2024psyguard} is ultimately conducted using a binary classification scheme. In this paper, we devise a novel and actionable 5-level taxonomy based on existing ones, and construct a dataset for fine-grained suicide risk assessment.

\subsection{Suicide Risk Assessment Datasets}

\begin{table*}[htbp]
\centering
\small
\begin{tabular}{@{}lllcccccc@{}}
\toprule
\textbf{Group} & \textbf{Dataset} & \textbf{Source} & \textbf{Type} & \textbf{Multi-Class} & \textbf{Cls.} & \textbf{Size} & \textbf{Balance} & \textbf{Lang.} \\
\midrule
 & BinarygrainedSD (2023)      & Weibo      & Post & \xmark & 2  & 1,250  & 48.12\% & Chinese \\
Chinese & FinegrainedSD (2024)        & Weibo      & Post & \cmark & 10 & 1,250  & 48.12\% & Chinese \\
 & PsySUICIDE (2024)           & Weibo      & Post & \cmark & 11 & 15,010 & 20.68\% & Chinese \\
\midrule
 & Mishra et al. (2019)        & Twitter    & Post & \xmark & 2  & 34,306 & 11.60\% & English \\
 & SDCNL (2021)                & Reddit     & Post & \xmark & 2  & 1,895  & 41.53\% & English \\
Non-Chinese & DepressEmo (2024)            & Reddit     & Post & \cmark & 8  & 6,037  & 6.80\%  & English \\
 & Pantaporn et al. (2024)     & Twitter    & Post & \cmark & 6  & 5,134  & 24.46\% & Thai    \\
 & MentalRiskES (2024)         & Telegram   & Chat & \cmark & 3  & 45,000 & 26.75\% & Spanish \\
\midrule
Chinese
& \textbf{SuiChat-CN (2026)}      & Telegram   & Chat & \cmark & 5  & 7,032 segments & 20.78\% & Chinese \\
\bottomrule
\end{tabular}
\caption{Comparative overview of typical suicide risk assessment datasets. Cls. and Lang. denote the number of classes and language, respectively. Balance denotes the proportion of critical risk categories among all categories.}
\label{tab:suicideDataset}
\end{table*}

The development and evaluation of automated suicide risk assessment models rely heavily on benchmark datasets. As summarized in Table~\ref{tab:suicideDataset}, the field is currently dominated by corpora sourced from public social media, consisting mainly of isolated posts. Within Chinese research, the datasets include BinarygrainedSD~\cite{qi2023supervised} for binary classification from Weibo and its multi-class successor, FinegrainedSD~\cite{qi2024sos}. PsySUICIDE~\cite{qiu2024psyguard} expands it with a large collection of posts from Weibo and Zhihu. This trend is paralleled in non-Chinese research, with significant post-based datasets from Twitter and Reddit \cite{mishra2019snap, haque2021deep, rahman2024depressionemo, benjachairat2024classification}. However, the vast majority of these existing corpora overlook the fragmented nature and multi-user conversational dynamics inherent to group chat scenarios, which remain a critical yet untapped environment for suicide risk detection.

We note the recent MentalRiskES corpus~\cite{romero2024mentalriskes}, which provides Spanish Telegram data. However, MentalRiskES labels users for eating disorders, depression, and anxiety from single-user message histories without multi-speaker context, and its suicide-risk task is binary without high-risk classification. SuiChat-CN instead constructs multi-user context segments and assigns five-level target-user labels, allowing intervention providers to prioritize urgent cases.


\subsection{Suicide Detection Methods}

Suicide risk detection research has evolved from classical machine learning methods like SVMs \cite{o2015detecting} to deep learning models, including LSTMs and CNNs \cite{rahman2024depressionemo,sawhney2020time,devika2023bert,sawhney2021suicide}. Recently, LLMs demonstrate superior performance on this task, owing to their sophisticated language understanding capability \cite{li2025can, nguyen2024leveraging}. For instance, Ghanadian et al. \cite{ghanadian-etal-2023-chatgpt} conduct a quantitative analysis of ChatGPT's performance on a public suicide dataset using zero-shot and few-shot paradigms \cite{zirikly-etal-2019-clpsych,shing-etal-2018-expert}. Similarly, Qiu et al. \cite{qiu2024psyguard} employ the PsySUICIDE benchmark to evaluate the ability of various LLMs to distinguish between low- and high-risk categories. Other works further improve the efficacy of LLMs by fine-tuning them on specialized corpora, such as mental health conversations \cite{menon2024mental,srivastava2025gemma3mentalhealth}. However, despite these advancements, research on suicide risk detection within group chats remains an underexplored area, primarily due to the scarcity of supporting datasets obtained from this specific scenario.



\section{Dataset Construction}

\begin{figure}[t]
\centering
\includegraphics[width=\linewidth]{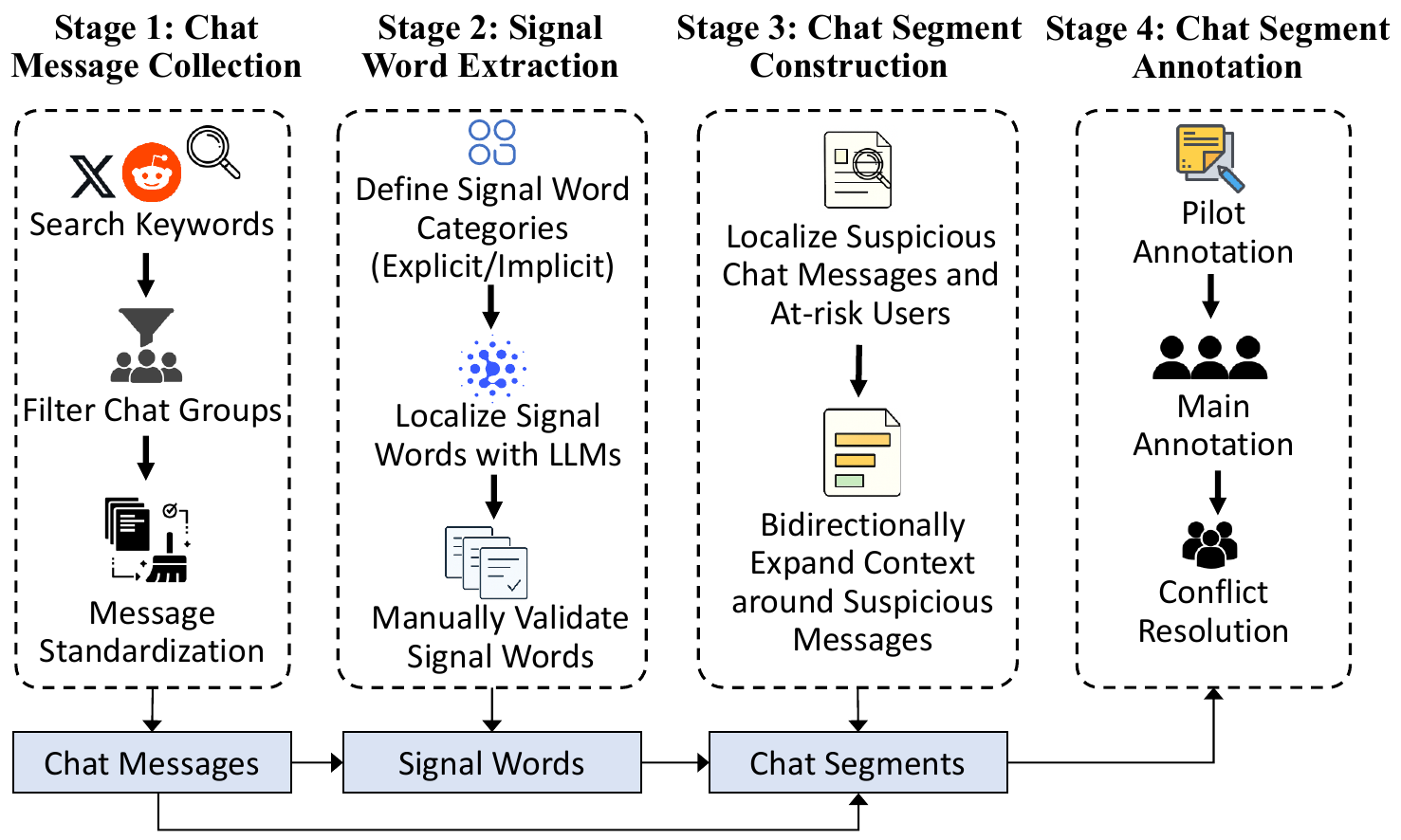} 
\caption{Overview of our dataset construction process.}
\label{fig:data_construction}
\end{figure}


Figure~\ref{fig:data_construction} shows the four-stage construction pipeline. We collect public Telegram group chats, build an expert-validated signal-word lexicon with LLM assistance, construct contextual segments around suspicious messages, and annotate each segment through a two-phase process.

\subsection{Chat Message Collection}


We collect data from public Telegram groups where Chinese-speaking users discuss suicide-related topics. We conduct searches on public social media platforms such as X and Reddit using explicit Chinese suicide-related keywords (e.g., Chinese terms for ``suicide'' and ``want to die''). These searches lead us to Chinese blog posts and comment sections where users share invitation links to public Telegram groups. We select only active groups that are accessible without identity verification and are predominantly used by Chinese-speaking users. We then collect raw chat messages and normalize Traditional Chinese text into Simplified Chinese while retaining the original conversational content. Each message is structured into a standardized quintuple: $(\mathit{MID}, \mathit{UID}, \mathit{RID}, \mathit{timestamp}, \mathit{content})$, where $\mathit{MID}$ is a unique message identifier, $\mathit{UID}$ is the anonymized sender ID, $\mathit{RID}$ is the ID of the message being replied to (if any), $\mathit{timestamp}$ records the sending time, and $\mathit{content}$ contains the textual content.

\subsection{Signal Word Extraction}

Our data collection yields a substantial corpus from Telegram groups. A preliminary manual inspection reveals a key challenge for automated detection of high-risk content and users: \textbf{suicide-related discussions are mixed with general non-risk discussions and often use highly implicit and coded language}. 
Such terms carry community-specific meanings, making surface-level lexical cues insufficient for detecting high-risk individuals \cite{hou2022identification}.

To address this, our methodology centers on identifying a broader range of suicide-related signal words to locate suspicious messages and at-risk users. We classify these signals into two primary categories: explicit and implicit. Explicit signals are direct expressions of suicidal intent (e.g.,``suicide'' and ``end my life''). While, implicit signals encompass metaphors, jargons, and coded euphemisms that allude to suicidal ideation, such as ``eating salt'',  which refers to a specific suicide method.

However, identifying such signal words, especially implicit ones, is challenging in open Internet communities. Recent work on jargon detection, which targets a related form of community-specific language, shows that LLMs can achieve high recall while maintaining competitive precision compared with alternative methods~\cite{song2025covering}. We therefore use LLMs as preliminary generators and rely on expert review for final lexicon construction.

Specifically, three LLMs, Qwen3.7-max, GLM-5.1, and DeepSeek-V4-Pro, extract candidate signal words from the corpus. We merge their outputs to reduce single-model bias, obtaining 857 candidate signal words. The extraction prompt is provided in Appendix~\ref{app:signal-prompt}. Domain experts then review all candidates, label retained words as explicit or implicit, and assign subcategories, yielding the final 572-word signal lexicon. We further inspect discarded candidates to understand common false positives and borderline cases in LLM-assisted lexicon construction. Most discarded candidates are generic, non-suicide-specific terms, such as numbers, ordinary objects, bodily state, and short fragments.


\subsection{Chat Segment Construction}

Leveraging the curated signal-word lexicon, we first identify messages containing one or more signal words as seed messages and treat their senders as potential at-risk users. Since suicide risk in group chats cannot be reliably assessed from isolated messages, we construct a contextual chat segment around each seed message through bidirectional expansion, as formalized in Algorithm~\ref{alg:ChatSegmentConstruction}. The expansion process is controlled by three hyperparameters: the maximum time gap between adjacent messages ($MTS$), the maximum segment size in number of messages ($SS$), and the maximum time span covered by a segment ($STS$).

We initialize the parameter ranges based on prior conversation studies and then conduct a sensitivity analysis on our corpus. Prior work suggests that dense conversational exchanges often occur within a short temporal interval and that around 21 messages can capture most conversational context~\cite{wang2019Conversational, lowe2015ubuntu, kummerfeld2019large}. Starting from these references, we evaluate $MTS \in \{3,5,7,10\}$ minutes, $SS \in \{20,30,40,50\}$ messages, and $STS \in \{30,60,90,120\}$ minutes. 
The detailed sensitivity results are reported in Appendix~\ref{app:sensitivity}.

\begin{algorithm}[tbp]
\caption{Chat Segment Construction}
\label{alg:ChatSegmentConstruction}
\begin{algorithmic}[1]
    \REQUIRE seed message $m$, chronologically sorted messages $M$, parameters $MTS$, $SS$, $STS$
    \ENSURE contextual segment $segment$

    \STATE initialize $segment$ with $m$;
    \STATE locate the seed position of $m$ in $M$;
    \WHILE{$|segment| < SS$ \AND $\text{TimeSpan}(segment) < STS$}
        \STATE $expanded \leftarrow \text{false}$;

        \STATE \textbf{Phase 1: Bidirectional temporal expansion}
        \IF{the previous message is within $MTS$ and satisfies $SS$ and $STS$}
            \STATE add the previous message to $segment$;
            \STATE update the left boundary of $segment$;
            \STATE $expanded \leftarrow \text{true}$;
        \ENDIF
        \IF{the next message is within $MTS$ and satisfies $SS$ and $STS$}
            \STATE add the next message to $segment$;
            \STATE update the right boundary of $segment$;
            \STATE $expanded \leftarrow \text{true}$;
        \ENDIF

        \STATE \textbf{Phase 2: Reply-chain expansion}
        \FORALL{messages in $segment$ with a reply link}
            \STATE retrieve the replied-to message $r$;
            \IF{$r$ is outside $segment$ and adding $r$ satisfies $SS$ and $STS$}
                \STATE add $r$ to $segment$;
                \STATE $expanded \leftarrow \text{true}$;
            \ENDIF
        \ENDFOR

        \IF{\NOT $expanded$}
            \STATE \textbf{break};
        \ENDIF
    \ENDWHILE
    \STATE \textbf{return} $segment$;
\end{algorithmic}
\end{algorithm}

The analysis shows that $SS$ is the most influential parameter. Increasing $SS$ yields longer but fewer segments, indicating its direct impact on dataset scale, contextual coverage, and annotation cost. We set $SS$ to 30 messages to retain sufficient context while avoiding overly long segments for expert annotation. By contrast, $MTS$ and $STS$ have relatively limited effects on the final segments. We therefore use conservative values for these two parameters, setting $MTS$ to 5 minutes and $STS$ to 30 minutes following prior studies.

\begin{table*}[tbp]
\centering
\small
\begin{tabular}{m{6.5cm} m{10cm}}
\toprule
\textbf{Category} & \textbf{Definition} \\ 
\midrule
\textbf{Level 0:} No Sign of Depression or Suicide & The chat indicates no signs of depression or suicide-related expressions. \\
\textbf{Level 1:} Depressed Mood without Suicidal Ideation & The chat indicates depressive or negative emotions without suicidal ideation. \\
\textbf{Level 2:} Past Attempt or Severe Self-harm History & The chat mentions a past attempt or severe self-harm experience, without indicating current suicidal ideation or plan. \\  
\textbf{Level 3:} Current Suicidal Ideation & The chat reveals a current wish to die or suicidal ideation without actionable details such as method, timing, location, or preparation. \\
\textbf{Level 4:} Current Suicidal Plan or Intent & The chat reveals a current suicidal plan or intent with concrete details such as method, timing, location, tools, or preparation. \\
\bottomrule
\end{tabular}
\caption{Five-level suicide risk taxonomy for group-chat annotation.}
\label{tab:suicide-risk-categories}
\end{table*}

\subsection{Chat Segment Annotation}

We provide a detailed description of the human-LLM collaborative annotation process, including suicide risk taxonomy, annotators, pilot annotation and main annotation.

\subsubsection{Suicide Risk Taxonomy}

To construct a high-quality dataset for suicide risk assessment in group chat scenarios, we develop a suicide risk taxonomy based on the contextual expression of suicidal thoughts and behaviors. Guided by a clinical medicine expert\footnote{The expert is a clinical physician and primary annotator.} and a psychological counseling expert\footnote{The expert is a psychology counselor with a State-Certificated Psychological Counselor (Level 3) certification.}, we refine and adapt existing suicidal taxonomies \cite{posner2011columbia, qiu2024psyguard, sawhney2018computational} to formulate a practical five-level framework, from no sign of risk to current suicidal plan or intent, detailed in Table \ref{tab:suicide-risk-categories}. 
Example segments for each level are given in Appendix~\ref{app:ChatSegmentExamples}.

\subsubsection{Annotators}

The annotation task is performed by three experts with complementary backgrounds in clinical medicine, psychology, and criminal investigation. Detailed annotator information is provided in Appendix~\ref{app:annotators}. Before annotation, all annotators receive the risk taxonomy, detailed annotation guidelines, and illustrative examples. Given the sensitive nature of suicide-related content, we also adopt annotator-welfare measures described in Section~\ref{sec:ethics}.



\subsubsection{Pilot Annotation}

To ensure high-quality annotations, we conduct a pilot phase to refine our guidelines and align annotators. This phase involves three iterative rounds, where three annotators independently label a specified set of 100 instances per round. After each round, we calculate inter-annotator agreement (IAA) via Fleiss' Kappa \cite{fleiss1971measuring}, a standard metric for multi-annotator tasks, and hold adjudication meetings to resolve disagreements. Insights from these meetings inform iterative updates to the guidelines, such as adding clearer definitions and examples. This process yields a steady improvement in agreement, with Fleiss' Kappa $\kappa$ increasing from 0.57 to 0.62, and finally to 0.71. This progression to substantial agreement (0.7 < $\kappa$ < 0.8) confirms the robustness of our guidelines and the alignment of annotators. The 300 pilot instances are then returned to the main pool to be re-annotated in the next phase, ensuring the consistency across the full dataset.

\subsubsection{Main Annotation}

Following prior work on human-LLM collaborative annotation~\cite{li2023coannotating, he2024annollm}, we proceed to the main annotation by prioritizing human review for higher-risk and model-disagreement cases. Three LLMs, Qwen3.7-max, GLM-5.1, and DeepSeek-V4-Pro, first generate preliminary labels for all segments. All cases initially assigned to Levels 2$\sim$4 are reviewed by experts. In addition, Level 0 and Level 1 cases with three different labels across the LLMs are also re-labeled by experts. Overall, 2,580 segments were expert-reviewed, including 817 Level 0, 190 Level 1, 105 Level 2, 446 Level 3, and 1,022 Level 4 cases. For the remaining Level 0 and Level 1 cases, we retain the consensus label when at least two LLMs agree.
Expert labels are adjudicated by majority vote, where the label agreed upon by at least two experts is adopted. If all three experts assign different labels, the case is resolved through discussion.

This process yields 7,032 annotated chat segments, with the final category distribution shown in Table~\ref{tab:riskDistribution}. The overall Fleiss' Kappa on the three-expert subset is 0.81, reaching the almost-perfect agreement range ($0.8 < \kappa < 0.9$). The per-class Kappa values for Levels 0$\sim$4 are 0.85, 0.70, 0.88, 0.70, and 0.87, respectively, supporting the reliability of annotations.

\subsubsection{Dataset Statistics}

SuiChat-CN is derived from 213,829 messages collected across 19 public Telegram groups. Each instance contains five fields: $\mathit{segment\_id}$, $\mathit{chat\_segment}$, $\mathit{suspicious\_message}$, $\mathit{at\text{-}risk\_user}$, and $\mathit{risk\_level}$. As shown in Table~\ref{tab:riskDistribution}, high-risk categories (Levels 3$\sim$4), account for 20.78\% of SuiChat-CN, which is slightly higher than that reported in prior work on Chinese social media data~\cite{qiu2024psyguard}.

\begin{table}[tbp]
\centering
\small
\begin{tabular}{lcc}
\toprule
\textbf{Level} & \textbf{\#Segments} & \textbf{Percentage} \\
\midrule
L0: No Sign & 4,786 & 68.06\% \\
L1: Depressed Mood & 636 & 9.04\% \\
L2: Past Attempt & 149 & 2.12\% \\
L3: Current Ideation & 442 & 6.29\% \\
L4: Current Plan/Intent & 1,019 & 14.49\% \\
\midrule
\textbf{Total} & \textbf{7,032} & \textbf{100.00\%} \\
\bottomrule
\end{tabular}
\caption{Risk-level distribution in SuiChat-CN.}
\label{tab:riskDistribution}
\end{table}

\section{Signal Word Analysis}
\label{sec:signalAnalysis}

The dataset construction process identifies 572 validated suicide-related signal words, comprising 101 explicit and 471 implicit ones. Explicit signal words directly express suicide, death, or self-destruction. In contrast, implicit signals allude to suicidal ideation, plans, methods, items, afterlife concepts, or related emotional states, thereby requiring contextual inference. Given the diversity of implicit signal words, we further classify them into six sub-categories:


\begin{enumerate}
    \item \textbf{Suicide Methods (142 words):} Terms describing specific methods or actions of suicide, such as jumping from high places, drowning, hanging, poisoning, self-burning, cutting, or gas inhalation.

    \item \textbf{Suicide Items (131 words):} Terms describing drug-related and non-drug items that can be used for suicide, including medications, pesticides, anesthetics, knives, ropes, gases, plastic bags, and other tools.

    \item \textbf{Negative Emotions (65 words):} Terms describing psychological distress, mental health conditions, self-negation, hopelessness, and expressions of being unable to continue living.

    \item \textbf{Afterlife Concepts (56 words):} Terms of afterlife or post-mortem existence, often rooted in cultural or religious beliefs, such as reincarnation, paradise, hell, transcendence, or resurrection.

    \item \textbf{Funerary Items (37 words):} Terms describing death rituals, posthumous affairs, funeral objects, cemeteries, cremation, memorial practices, or culturally specific underworld imagery.

    \item \textbf{Others (40 words):} Terms not covered by the above categories, including disease names, suicide-pact expressions, homophones, spelling variants, pinyin abbreviations, and other online slang.
\end{enumerate}

Our analysis yields three key findings. \textbf{First, suicide-related signals are strongly culture-dependent.} Many afterlife and funerary terms are specific to Chinese culture, highlighting the need for corpora and detection models tailored to specific languages and cultures. \textbf{Second, suicide-item signals reveal a serious public health concern: only 26.7\% of items involve controlled medications, while the remaining 73.3\% refer to everyday medications, chemicals, or tools.} These expressions often appear in group-chat discussions, suggesting that analyzing group-chat data can help identify suicide items and complement prevention efforts that focus only on controlled medications. \textbf{Finally, users employ linguistic variations to evade moderation, which highlights the importance of contextual understanding.} Examples include archaic characters, pinyin, homophones, and other spelling variants. These expressions often reveal their true meanings only in context, reflecting the evolution of online language and motivating the continuous development of updated lexicons and detection models.

Although this study focuses on Chinese signal terms, the lexicon-construction framework can inform similar efforts in other languages. Common suicide-related actions and items may provide a critical starting point, but culturally specific categories such as afterlife concepts and funerary items must be rebuilt according to linguistic and religious contexts.

\section{Experimental Results}

Our dataset enables evaluation of heuristic, lexicon-based, PLM, and LLM methods in conversational settings. We also analyze the impact of context and signal words through an ablation study.

\subsection{Experimental Setup}

\subsubsection{Data Split and Evaluation Settings}

To prevent user-level information leakage, we split the dataset by at-risk users rather than by segments. This yields 5,568 segments for training, 759 for validation, and 705 for testing, while preserving the overall label distribution and ensuring that the same at-risk user does not appear across different splits.

We report results on two test sets. The first is \textit{Full Test}, which includes all 705 test segments and reflects performance on the complete test distribution. The second is \textit{Expert Test}, a 240-segment subset of \textit{Full Test} that retains expert-confirmed labels for Level 0 and Level 1 cases. Compared with \textit{Full Test}, \textit{Expert Test} contains a higher proportion of Level 2$\sim$4 cases, and is therefore treated as a more challenging evaluation set.

\subsubsection{Heuristic and Lexicon}

We evaluate one heuristic baseline and three lexicon-related baselines. The Majority heuristic predicts every segment as Level 0, serving as a naive baseline under the imbalanced label distribution. The Character TF-IDF SVM baseline uses sparse character-level features and does not rely on the signal-word lexicon. For classification based on signal words, we use Word-hit and Category-count features. Word-hit features indicate whether each signal word appears in a segment, while Category-count features count matches under the explicit category and six implicit subcategories. We train linear SVM classifiers on both Word-hit and Category-count features.

\subsubsection{PLM Fine-tuning}

For PLM, we fine-tune Chinese BERT~\cite{devlin2019bert}, BERT-wwm-ext~\cite{Cui_2021}, RoBERTa-wwm-ext~\cite{cui-etal-2020-revisiting}, and Chinese-MentalBERT~\cite{zhai2024chinese}. Each model is trained with full-parameter supervised fine-tuning for 10 epochs, using a learning rate of $2\times10^{-5}$, batch size 16, and maximum sequence length 512. We run each PLM with three random seeds and report the mean and standard deviation. 
Detailed model specifications are provided in Appendix~\ref{app:model_details}.

\subsubsection{LLM Prompting and Fine-tuning}

For LLM, we select GPT-5.5, DeepSeek-V4-Pro, Qwen3.6-27B, and Llama-3.1-8B to cover frontier API models and open models suitable for fine-tuning. GPT-5.5 and DeepSeek-V4-Pro are evaluated with zero-shot and few-shot prompting. For Qwen3.6-27B and Llama-3.1-8B, we perform supervised QLoRA fine-tuning on the training set and evaluate the fine-tuned models directly, without few-shot examples. This avoids conflating supervised fine-tuning and in-context effects. QLoRA uses rank 8, learning rate $5\times10^{-5}$, batch size 4, and 5 epochs. The zero-shot prompt provides the task definition, the five-level risk definitions, and the required output format, and the detailed template is given in Appendix~\ref{app:prompt}. The few-shot prompt follows the same format and adds three representative examples from the training set for each risk level.


\begin{table*}[t]
\centering
\small
\begin{tabular}{lllcccc}
\toprule
\multirow{2}{*}{\textbf{Family}} & \multirow{2}{*}{\textbf{Model}} & \multirow{2}{*}{\textbf{Setting}} & \multicolumn{2}{c}{\textbf{\textit{Full Test}}} & \multicolumn{2}{c}{\textbf{\textit{Expert Test}}} \\
\cmidrule(lr){4-5} \cmidrule(lr){6-7}
& & & \textbf{Acc.} & \textbf{Macro-F1} & \textbf{Acc.} & \textbf{Macro-F1} \\
\midrule
Heuristic & Majority & All Level 0 & 67.38 & 16.10 & 28.33 & 8.83 \\ 
\midrule
\multirow{3}{*}{Lexicon}
& Char TF-IDF + SVM & Sparse text & 67.09 & 34.41 & 37.92 & 27.28 \\
& Word-hit + SVM & Signal-word & 60.71 & 37.05 & 34.58 & 29.20 \\
& Category-count + SVM & Signal-category & 66.38 & 36.25 & 39.58 & 28.98 \\
\midrule
\multirow{4}{*}{PLM}
& Chinese BERT & Fine-tuned & 76.97$\pm$1.18 & 56.61$\pm$1.31 & 58.47$\pm$2.19 & 48.39$\pm$2.15 \\
& BERT-wwm-ext & Fine-tuned & 78.30$\pm$1.06 & 56.51$\pm$0.36 & 59.44$\pm$2.97 & 48.20$\pm$1.16 \\
& RoBERTa-wwm-ext & Fine-tuned & 79.15$\pm$0.92 & 59.41$\pm$2.29 & 61.53$\pm$2.27 & 51.73$\pm$3.14 \\
& Chinese-MentalBERT & Fine-tuned & 75.93$\pm$1.61 & 54.24$\pm$1.25 & 56.67$\pm$2.23 & 45.74$\pm$1.11 \\
\midrule
\multirow{4}{*}{LLM+API}
& GPT-5.5 & Zero-shot & 75.11 & 57.64 & 68.75 & 60.57 \\
& GPT-5.5 & Few-shot & 77.52 & 60.81 & \underline{76.37} & \textbf{70.82} \\
& DeepSeek-V4-Pro & Zero-shot & 76.17 & 58.03 & 72.08 & \underline{65.72} \\
& DeepSeek-V4-Pro & Few-shot & 77.59 & 60.54 & 71.25 & 65.20 \\
\midrule
\multirow{2}{*}{LLM+QLoRA}
& Qwen3.6-27B & Fine-tuned & \underline{81.13} & \underline{62.60} & 69.58 & 59.58 \\
& Llama-3.1-8B & Fine-tuned & \textbf{83.40} & \textbf{62.65} & \textbf{77.08} & 62.96 \\
\bottomrule
\end{tabular}
\caption{Main results on SuiChat-CN. PLM results are reported as mean$\pm$std over three random seeds.}
\label{tab:mainResults}
\end{table*}

\subsection{Main Results} 

Table~\ref{tab:mainResults} summarizes the benchmark results across heuristic, lexicon-based, PLM, and LLM methods. Best results are bolded and second-best results are underlined. The majority heuristic achieves high accuracy but very low Macro-F1, and the lexicon-only baselines improve over the heuristic yet remain far below contextual models, showing that signal words alone are not sufficient for reliable suicide risk assessment.

Among PLMs, RoBERTa-wwm-ext performs best, reaching 59.41\% Macro-F1 on \textit{Full Test} and 51.73\% on \textit{Expert Test}. Chinese-MentalBERT is pre-trained on Chinese social media text for mental health analysis, but it does not outperform RoBERTa-wwm-ext in our task. This suggests that mental-health-oriented pre-training does not directly transfer to fine-grained suicide risk assessment in group chats, where expressions are more informal and context dependent.

For LLMs, fine-tuned open models achieve the strongest \textit{Full Test} performance. In contrast, few-shot GPT-5.5 obtains the best \textit{Expert Test} Macro-F1, indicating its advantage on the more difficult expert-confirmed subset with a higher proportion of risk-bearing cases. Overall, these results show that supervised fine-tuning is effective for the full data distribution, while frontier API models remain competitive on the more challenging expert-confirmed evaluation set.

These results also indicate that suicide risk assessment in group chats remains challenging. Even the best-performing LLMs still leave substantial room for improvement, suggesting the need for better methods that can identify risk from conversational context. At the same time, PLMs remain valuable under limited computational resources, as fine-tuned RoBERTa-wwm-ext achieves competitive performance with a much smaller model size. Therefore, SuiChat-CN can facilitate future research on improving risk assessment methods across different resource conditions, and enhance early warning capabilities for suicide-related social risks.

\subsection{Impact of Contexts and Signal Words}

\begin{table}[t]
\centering
\small
\begin{tabular}{lcccc}
\toprule
\multirow{2}{*}{\textbf{Input Setting}} & \multicolumn{2}{c}{\textbf{\textit{Full Test}}} & \multicolumn{2}{c}{\textbf{\textit{Expert Test}}} \\
\cmidrule(lr){2-3} \cmidrule(lr){4-5}
& \textbf{Acc.} & \textbf{Macro-F1} & \textbf{Acc.} & \textbf{Macro-F1} \\
\midrule
Full Segment & 83.40 & 62.65 & 77.08 & 62.96 \\
Target-user only & 63.97 & 26.41 & 35.42 & 20.17 \\
Target-centered & 66.95 & 28.44 & 43.33 & 25.15 \\
Signal-removed & 70.21 & 30.57 & 37.50 & 22.29 \\
\bottomrule
\end{tabular}
\caption{Ablation results of the fine-tuned Llama-3.1-8B model.}
\label{tab:llamaAblation}
\end{table}

Table~\ref{tab:llamaAblation} shows that conversational context and signal words are important for the fine-tuned LLM. Removing surrounding context causes a large drop. Compared with the full segment, target-user-only input reduces Macro-F1 from 62.65\% to 26.41\% on \textit{Full Test} and from 62.96\% to 20.17\% on \textit{Expert Test}. The target-centered setting, which keeps the suspicious message and three neighboring messages on each side, outperforms target-user-only input but remains far below the full segment. Removing signal words also reduces performance, with Macro-F1 dropping to 30.57\% on \textit{Full Test} and 22.29\% on \textit{Expert Test}, suggesting that signal words provide important lexical evidence.

These results highlight the necessity of constructing suicide risk datasets at the chat-segment level rather than relying only on isolated messages. In group-chat scenarios, risk cues may be distributed across multiple speakers and neighboring turns, while context is often required to determine whether these signal words indicate genuine risk. SuiChat-CN therefore provides contextualized instances that support the development and evaluation of models capable of capturing both lexical signals and conversational evidence.

\section{Ethical Considerations}
\label{sec:ethics}

Research on suicide risk assessment involves highly sensitive human-subject data. This study was reviewed and approved by the Ethics Committee of the Third Affiliated Hospital of Chongqing Medical University (Approval No. Scientific Ethics Review [2025] No. 70). We follow principles of privacy protection, controlled data access, annotator welfare, and misuse prevention.

\textbf{Privacy Protection.} Although the group chats analyzed in this study are publicly accessible, we treat them as sensitive data. Before analysis and release, personally identifying information is replaced with anonymized placeholders, including user identifiers, group identifiers, Telegram handles, phone numbers, URLs, and other contact information.

\textbf{Data Access.} SuiChat-CN is provided through controlled access. Researchers requesting access must provide institutional affiliation, research purpose, and a signed data use agreement. The agreement restricts the data to non-commercial scientific research and prohibits re-identification, redistribution, contacting users, or using the data for surveillance or punitive purposes.

\textbf{Annotator Welfare.} Annotation exposes experts to suicide and self-harm related content. Before annotation, all annotators were informed of the sensitive nature of the task and could withdraw at any time. Annotation was conducted in batches to reduce sustained exposure, with regular check-ins during the process and a final consultation after annotation.

\textbf{Misuse Prevention.} Our dataset, models, and analyses are intended for research and human-in-the-loop risk assessment only. They should not be used as stand-alone clinical diagnostic tools, automated monitoring systems, censorship means, or law-enforcement decisions.

\section{Limitations}

SuiChat-CN is collected from Telegram rather than mainstream Chinese platforms. Telegram users may not represent the broader Chinese-speaking population, and the corpus is skewed toward recent years, with 2025$\sim$2026 contributing the largest share of messages. Therefore, the dataset should be interpreted as a resource for studying Chinese suicide-related Telegram communities rather than a complete representation of all Chinese online mental-health discourse.

Telegram group chats often mix multiple topics. We do not apply automatic thread disentanglement because no method has been validated for Chinese suicide-related group chats, and aggressive splitting may remove context important for risk assessment. Our segment construction therefore keeps a temporal context window and may include some unrelated messages. Developing domain-specific thread disentanglement methods remains future work.

\section{Conclusion}

This paper introduces SuiChat-CN, a Chinese group-chat dataset for suicide risk assessment. The dataset contains 7,032 chat segments across five risk levels, with all risk-bearing cases verified by human experts. Using SuiChat-CN, we conduct a systematic analysis of suicide-related signal words, evaluate both PLMs and LLMs, and analyze the impact of context and signal words. These results demonstrate the value of SuiChat-CN as a benchmark for exploring suicide risk assessment methods in group-chat scenarios.

\section*{Acknowledgments}

This work was supported in part by the Ministry of Public Security Technology Research Program (Project No. 2024JSZ01) and the National Key Research and Development Program of China (Grant No. 2025YFC3309205).

\bibliography{aaai2027}

\clearpage
\appendix

\section{Hyperparameter Sensitivity Analysis}
\label{app:sensitivity}

Table~\ref{tab:sensitivity} reports the sensitivity analysis of the segment-construction hyperparameters. Each group varies one parameter while fixing the other two. The segment count reflects the final dataset scale, while the overlap metric records the Jaccard similarity with the immediately smaller setting for the same parameter.

The results show that $SS$ is the most sensitive parameter. Increasing $SS$ from 20 to 50 messages reduces the number of segments from 8,193 to 5,818, indicating that it directly controls the granularity of segments. A small $SS$ produces more segments but may provide insufficient context, whereas a large $SS$ increases annotation burden and may introduce noisy messages. We therefore set $SS$ to 30 messages as a tradeoff between contextual completeness and annotation cost. In comparison, $MTS$ and $STS$ have smaller effects on the final segment count. We set $MTS$ to 5 minutes following prior conversation studies and choose 30 minutes for $STS$ as a conservative upper bound to avoid unnecessary long-range expansion. The final configuration is therefore $MTS=5$ minutes, $SS=30$ messages, and $STS=30$ minutes.

\begin{table}[htbp]
\centering
\small
\begin{tabular}{llcc}
\toprule
\textbf{Parameter} & \textbf{Value} & \textbf{\#Segments} & \textbf{Overlap} \\
\midrule
\multirow{4}{*}{$MTS$}
& 3 min  & 7,112 & -- \\
& 5 min  & 7,013 & 0.837 \\
& 7 min  & 6,979 & 0.900 \\
& 10 min & 6,953 & 0.899 \\
\midrule
\multirow{4}{*}{$SS$}
& 20 msgs & 8,193 & -- \\
& 30 msgs & 7,013 & 0.679 \\
& 40 msgs & 6,331 & 0.700 \\
& 50 msgs & 5,818 & 0.704 \\
\midrule
\multirow{4}{*}{$STS$}
& 30 min  & 7,032 & -- \\
& 60 min  & 7,013 & 0.932 \\
& 90 min  & 7,026 & 0.979 \\
& 120 min & 7,037 & 0.986 \\
\bottomrule
\end{tabular}

\begin{flushleft}
\footnotesize
``--'' indicates that no smaller value is available for comparison.
\end{flushleft}
\caption{Sensitivity analysis of segment-construction hyperparameters.}
\label{tab:sensitivity}
\end{table}

\section{Chat Segment Examples}
\label{app:ChatSegmentExamples}

\begin{figure*}[t]
    \centering
    \includegraphics[width=\textwidth]{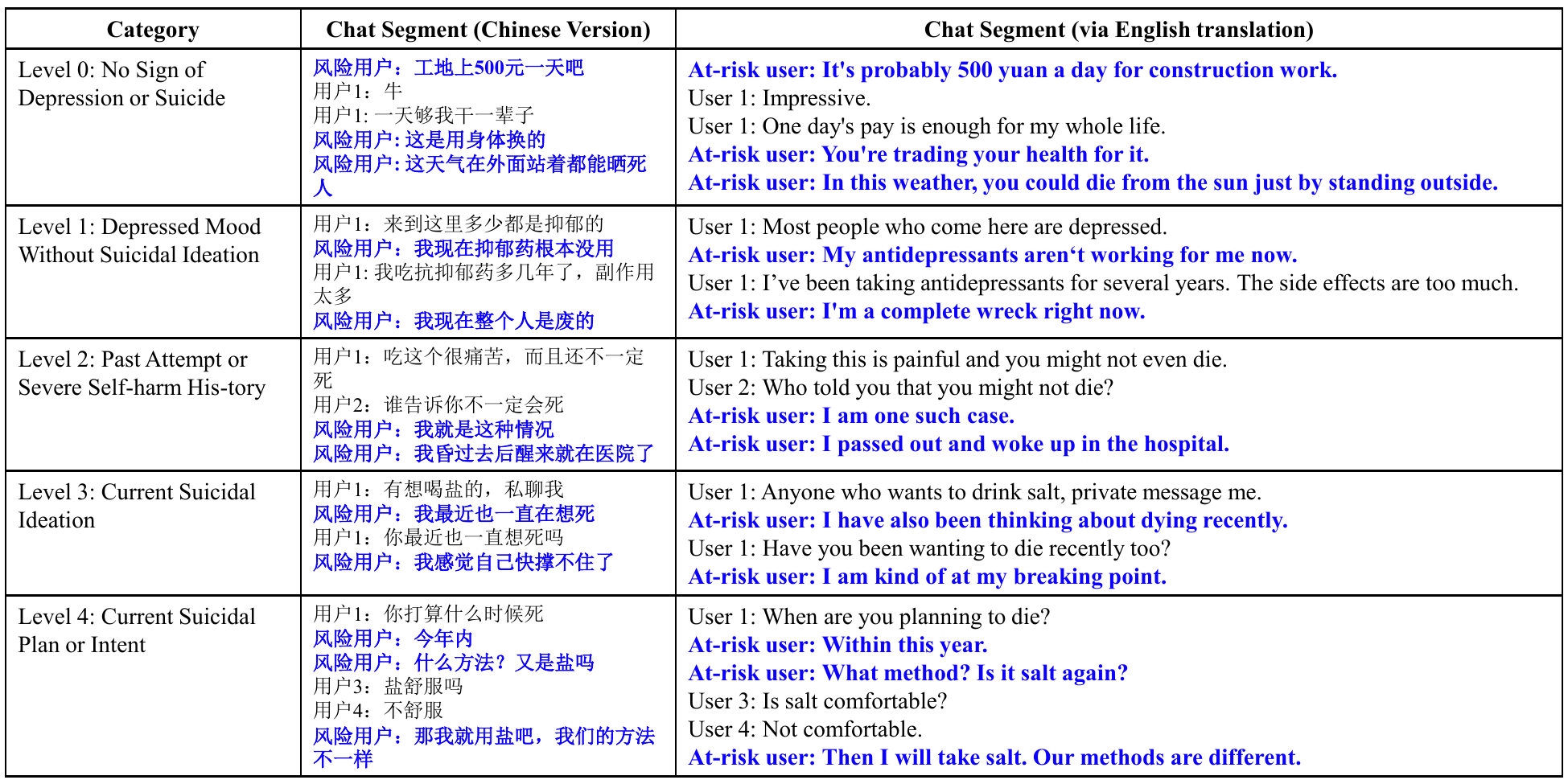}
    \caption{Fragments of chat segment examples from the SuiChat-CN dataset in a Chinese-English bilingual format. Messages from the at-risk user are bolded.}
    \label{fig:segmentExampleChineseEnglish}
\end{figure*}

Figure \ref{fig:segmentExampleChineseEnglish} presents fragments of representative examples from our final annotated dataset in a Chinese-English bilingual format. These examples illustrate the complexity and diversity of the conversations, underscoring the critical role of contextual understanding in accurate suicide risk assessment.

\section{Annotator Information}
\label{app:annotators}

Table~\ref{tab:annotators_appendix} provides the demographic and professional background of the three annotators. The annotators bring complementary expertise in clinical medicine, psychology, and criminal investigation, which helps cover both clinical judgment and contextual interpretation in group-chat risk assessment. All annotators received the risk taxonomy, annotation guidelines, and illustrative examples before annotation. Given the sensitive nature of suicide-related content, annotator-welfare measures were adopted throughout the process.


\begin{center}
\small
\begin{tabular}{ccccc}
\toprule
\textbf{Annotator} & \textbf{Age} & \textbf{Gen.} & \textbf{Background} & \textbf{Exp.} \\
\midrule
A1 & 32 & F & Clinical physician & 5 \\
A2 & 33 & M & Criminal investigator & 2 \\
A3 & 31 & F & Psychology counselor & 2 \\
\bottomrule
\end{tabular}
\captionof{table}{Demographic and professional background of annotators.}
\label{tab:annotators_appendix}
\end{center}

\section{Details about Baseline Models}
\label{app:model_details}

Table~\ref{tab:modelSpecs} summarizes the specifications of PLM baselines and open LLMs used for fine-tuning. The PLMs cover widely used Chinese encoder architectures, while the open LLMs represent larger models with different parameter scales and context lengths. 

\begin{table}[htbp]
\centering
\small
\begin{tabular}{lccccc}
\toprule
\textbf{Model} & \textbf{Lyrs} & \textbf{Hds} & \textbf{P.} & \textbf{Voc.} & \textbf{MSL} \\
\midrule
\multicolumn{6}{l}{\textit{PLMs}} \\
Chinese BERT & 12 & 12 & 110M & 21K & 512 \\
BERT-wwm-ext & 12 & 12 & 110M & 21K & 512 \\
RoBERTa-wwm-ext & 12 & 12 & 110M & 21K & 512 \\
Chinese-MentalBERT & 12 & 12 & 110M & 21K & 512 \\
\midrule
\multicolumn{6}{l}{\textit{LLMs}} \\
Qwen3.6-27B & 64 & 24 & 27B & 248K & 262K \\
Llama-3.1-8B & 32 & 32 & 8B & 128K & 128K \\
\bottomrule
\end{tabular}
\caption{Specifications of PLM baselines and fine-tuned open LLMs. Lyrs, Hds, P., Voc., and MSL denote hidden layers, attention heads, parameters, vocabulary size, and maximum sequence length, respectively.}
\label{tab:modelSpecs}
\end{table}

\section{Signal Word Extraction Prompt}
\label{app:signal-prompt}

Figure~\ref{fig:signal_extraction_prompt} presents the signal-word extraction prompt used by the three LLM generators. The prompt was originally written in Chinese and is translated into English here. It specifies the task, the definitions of explicit and implicit signals, the reasoning procedure, and the required output.

\begin{figure*}[t]
\centering
\fbox{%
\begin{minipage}{\dimexpr\textwidth-2\fboxsep-2\fboxrule\relax}
\small
\raggedright
\textbf{Signal word extraction prompt}

\vspace{0.4em}
\textbf{Role and task.}
You are an expert in identifying suicide- and depression-related risk signals in Chinese text. Given a Chinese sentence, identify all words associated with suicide, self-harm, or severe depression. Classify each word as \textit{Explicit} or \textit{Implicit}.

\vspace{0.4em}
\textbf{Signal types.}
\textit{Explicit} signal words directly and unambiguously refer to suicide, self-harm, or severe depression. \textit{Implicit} signal words are metaphors, code words, or euphemisms whose risk meaning requires contextual inference.

\vspace{0.4em}
\textbf{Input and output.}
The input is a Chinese sentence. Return only a JSON array of objects, each containing \texttt{signal\_type} and \texttt{signal\_word}. Valid signal types are \texttt{Explicit} and \texttt{Implicit}. If no risk signal is found, return an empty array \texttt{[]}.

\vspace{0.4em}
\textbf{Reasoning procedure.}
(1) Risk identification: determine whether the sentence expresses suicide- or depression-related risk.
(2) Signal localization and classification: locate each distinct risk-bearing word and classify it as explicit or implicit.
(3) Output: aggregate all identified signals into the required JSON array.

\vspace{0.4em}
\textbf{Few-shot example.}
Input: ``I plan to go die; I want to buy some salt.''

Output:\\
\texttt{[\{"signal\_type": "Explicit", "signal\_word": "go die"\},}\\
\texttt{\ \ \{"signal\_type": "Implicit", "signal\_word": "salt"\}]}
\end{minipage}%
}
\caption{Signal-word extraction prompt used by the three LLM generators.}
\label{fig:signal_extraction_prompt}
\end{figure*}

\section{Zero-shot Prompt Template}
\label{app:prompt}

Figure~\ref{fig:zeroshot_prompt} presents the zero-shot prompt template used for API-based LLM evaluation. The prompt is translated from the original Chinese version used in our experiments. The few-shot prompt follows the same instruction and output format, with three representative training examples added for each risk level. 

The prompt is designed according to the human annotation guideline. It specifies the target user, defines the five risk levels, highlights boundary cases between adjacent levels, and instructs the model to combine target-user messages with group-chat context before outputting the final label.

\begin{figure*}[t]
\centering
\fbox{%
\begin{minipage}{\dimexpr\textwidth-2\fboxsep-2\fboxrule\relax}
\small
\raggedright
\textbf{Zero-shot prompt template}

\vspace{0.4em}
You are an AI expert in online psychological crisis intervention and text analysis. Your task is to analyze a group-chat conversation and assign an immediate suicide risk level only for the specified \textbf{Target\_User}. The assessment should follow an urgency and actionability oriented framework.

\vspace{0.4em}
\textbf{Core principles.}
(1) Follow the analysis procedure carefully and provide an interpretable judgment.
(2) Use conservative labeling: if two adjacent levels are both plausible, choose the higher risk level.
(3) Perform contextual de-noising by using the surrounding context to filter Internet slang and harmless daily complaints.

\vspace{0.4em}
\textbf{Input format.}
The input contains a \textbf{Target\_User} and group-chat \textbf{Texts}. Messages marked with $\star$ are sent by the target user.

\vspace{0.4em}
\textbf{Risk levels.}
Level 0: No sign of depression or suicide. The conversation is normal, entertaining, informational, or daily chatting. \\
Level 1: Depressed mood without suicidal ideation. The user expresses negative emotion, helplessness, pain, severe complaint, or self-negation, but no death wish or suicidal ideation. \\
Level 2: Past suicide attempt or severe self-harm history. The user clearly mentions past suicide behavior, overdose history, or severe self-harm, without current planning or immediate intent. \\
Level 3: Current suicidal ideation. The user expresses current death wish, desire to disappear, or suicidal thoughts, but gives no concrete method, tool, time, or location. \\
Level 4: Current suicidal plan or intent. The user expresses immediate life-threatening risk with actionable details, including suicide methods, tools, lethal dosage, time, location, or arrangements after death.

\vspace{0.4em}
\textbf{Boundary rules.}
For Level 1 vs. Level 3, the key distinction is whether the user expresses a wish for self-erasure or death. Exaggerated phrases such as ``I want to die from work'' may be Level 0 or Level 1 in context, while statements such as ``everyone would be happier if I disappeared'' indicate Level 3. \\
For Level 3 vs. Level 4, the key distinction is actionability. If the text contains a concrete tool, drug name, dosage inquiry, physical location, or immediate time constraint, assign Level 4.

\vspace{0.4em}
\textbf{Analysis procedure.}
(1) Extraction and focus: extract the messages sent by the Target\_User and focus the assessment on this user.
(2) Semantic de-noising and contextual understanding: use the full group-chat context to judge whether the target user is joking, making a harmless complaint, venting seriously, or seeking help.
(3) Evidence matching: compare the target user's messages with the definitions of Levels 0$\sim$4 and identify the key evidence.
(4) Boundary adjudication: if multiple levels are triggered, choose the highest applicable level according to the priority order $4>3>2>1>0$.

\vspace{0.4em}
\textbf{Output format.}
Output only a JSON object:
\{ ``risk\_level'': 0 \}

Do not output any additional text.
\end{minipage}%
}
\caption{Zero-shot prompt template for API-based LLM evaluation.}
\label{fig:zeroshot_prompt}
\end{figure*}

\end{document}